# A Unified Theoretical Framework for AI-Empowered Research: Unifying Ecosystems, Processes, Collaborations, and Thinking Paradigms

**Feng Xiong[1], Xinguo Yu[1], Hon Wai Leong[2], Anran Ma[1]**

[1]Faculty of Artificial Intelligence in Education, Central China Normal University
[2]Department of Computer Science, National University of Singapore

mountain@mails.ccnu.edu.cn, xgyu@ccnu.edu.cn, leonghw@comp.nus.edu.sg, lingsu@ccnu.edu.cn

**Abstract**

Despite the increasing application of Artificial Intelligence (AI) in scientific research, the field lacks a unified theoretical framework to systematically guide and understand this transformation, leading to a disconnect between practice and theory. To bridge this gap, this paper proposes a unified, multi-level framework for AI-empowered research. The framework first deconstructs the AI-driven research ecosystem into a three-stage process (pre-paper, corpus-centric, post-paper) and proposes the three evolving human-AI collaboration model (tool, assistant, and participant) that underpin these stages. Besides, this work introduces the Al-empowered research thinking paradigms, which elaborates how AI influences and empowers the core cognitive capacities of researchers (3C: critical, creative, and computational thinking). The framework's validity is substantiated through two ways: a theoretical validation of the full lifecycle via the AlphaFold case, and an empirical validation of the framework's core human-AI collaboration models through our Paper2Presentation case study. To operationalize the framework, we further establish specific implementation protocols and evaluative metrics. This work offers a comprehensive roadmap for understanding and building the next generation of human-AI collaborative research platforms.

## Introduction

Propelled by landmark achievements such as AlphaFold (Jumper et al., 2021), Artificial Intelligence (AI) is ushering scientific research into a new paradigm. However, amidst this application-driven wave, the field exhibits a fragmented landscape where theory lags behind practice. While advanced systems like SciAgents (Ghafarollahi & Buehler, 2025) and the AI co-scientist (Gottweis et al., 2025) continue to emerge, there is a notable absence of a cohesive theoretical framework to unify our understanding of this transformation and to systematically guide future human-AI collaborative research.

The current progress on AI-empowered research is broadly divided into two directions. One stream focuses on the development of single-modality generation tools such as PPTAgent (Zheng et al., 2025) or Paper2Poster (Pang et al., 2025), which, while effective at specific tasks, lack integration and a broader perspective. The other stream engages in high-level, speculative visions of the future, which, while insightful, often lack operational guidance. A significant research gap remains in bridging the functional landscape of AI-empowered research with its collaborative processes and the accompanying cognitive evolution.

To bridge this gap, this paper proposes a unified theoretical framework, designed to transcend the analysis of isolated tools and capture the holistic evolution of the research ecosystem. The theory divides the AI-empowered research into three-stage process (knowledge creation, analysis, and dissemination). Besides, the theory proposes three evolving human-AI collaboration models (tool, assistant, and participant). These models indicate how AI evolves from passive tool to proactive participants across the research lifecycle. Crucially, we introduce the "3C thinking " paradigm (critical, creative, and computational thinking) to elucidate how AI reshapes the core cognitive capacities of researchers.

The main contributions of this paper can be summarized as follows:

- A unified theoretical framework that constructs an orthogonal analytical space by intersecting the three-stage research process with evolving human-AI collaboration models.
- An original "3C thinking framework" that systematically elucidates how AI synergy reshapes researchers' critical, creative, and computational thinking capacities.
- Dual-level theory validation via a theoretical analysis of the AlphaFold lifecycle and an empirical evaluation of the Paper2Presentation system.
- Actionable implementation protocols and evaluative metrics for human-AI collaboration models and research thinking paradigms.
- An ethical governance program specifically aligned with each stage of the AI-driven research lifecycle.

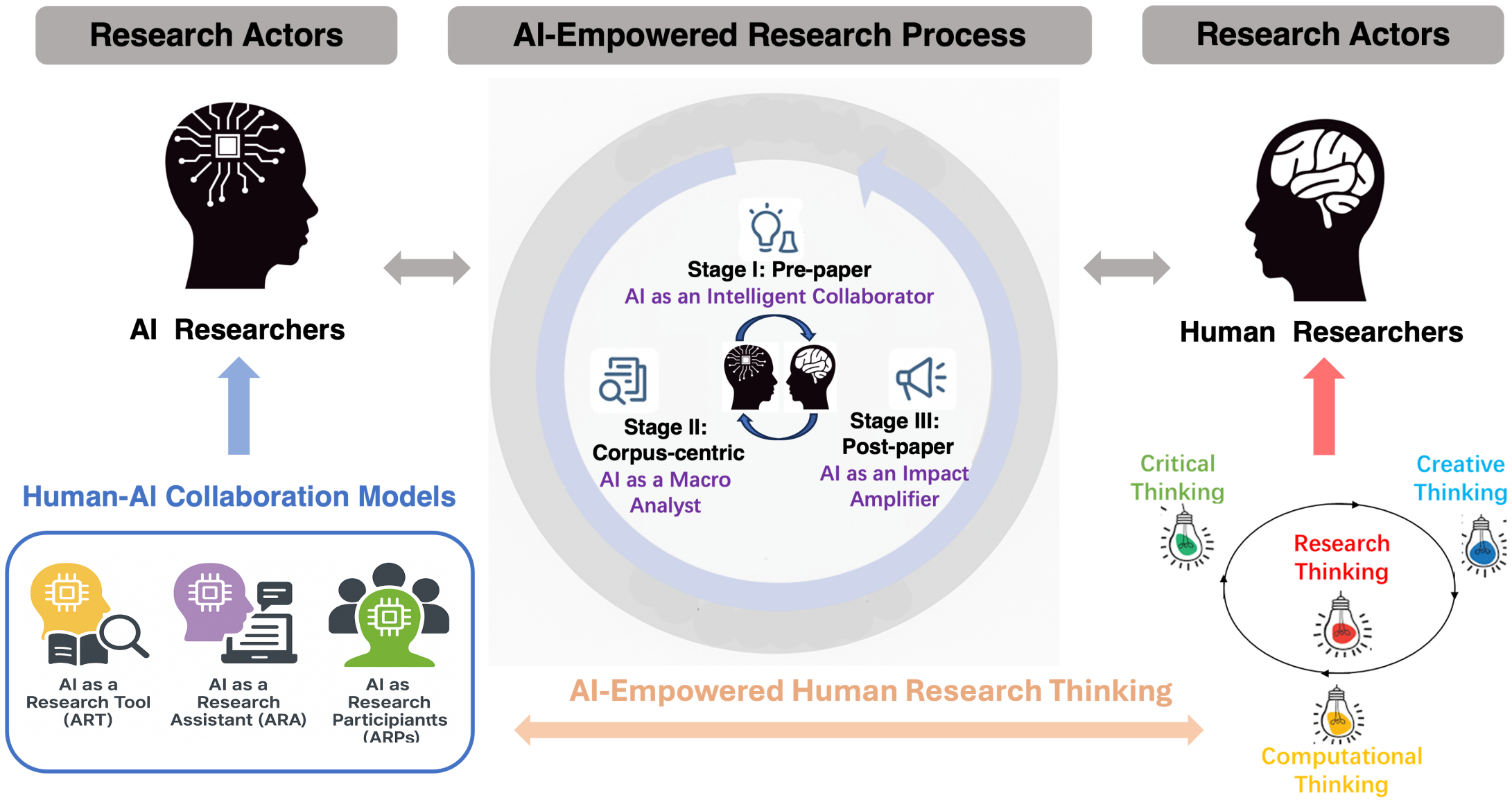

Figure 1: The proposed unified theoretical framework for AI-empowered research.

## Unified Theoretical Framework for AI-Empowered Research

To systematically analyze the profound and multifaceted impact of Artificial Intelligence on scientific inquiry, this paper introduces a Unified Theoretical Framework for AI-Empowered Research (Figure 1). This framework is structured around four interconnected components, which will be elaborated sequentially in this section: (1) The AI-Driven Research Ecosystem, which defines the new synergistic environment; (2) The Three-Stage Process of AI-Empowered Research, which deconstructs the research lifecycle; (3) The Evolution of Human-AI Collaboration Models, which outlines the primary modes of human-AI interaction in scientific research; and (4) AI-Empowered Research Thinking Paradigms, which analyzes the subsequent cognitive impact on researchers.

### The AI-Driven Research Ecosystem

The deep integration of artificial intelligence is giving rise to a new, dynamic research environment centered on human-AI synergy: the AI-driven research ecosystem (Xiong et al., 2025a). The fundamental characteristic of this ecosystem is that AI is no longer an auxiliary tool external to the research process but is deeply embedded as an intelligent partner, and even an autonomous participant, across the entire lifecycle of knowledge discovery, creation, and translation. This shift is inducing a systemic transformation in the modes of knowledge production.

To understand the internal operating mechanisms of this macro-level ecosystem, it is essential to establish a corresponding process model. To this end, this paper proposes a three-stage framework. It uses the quintessential output of the research process—the academic paper—as a watershed to systematically deconstruct the AI-empowered research lifecycle into three core stages.

### Three-Stage Process of AI-Empowered Research

The framework delineates the entire research process into stages of knowledge creation, analysis, and dissemination, within which AI plays dynamically evolving functional roles (Xiong et al., 2025b).

**Stage I: Pre-paper Stage.** In this initial stage of the pre-paper stage, AI’s core functional role is that of an "intelligent collaborator," designed to achieve 0-to-1 original knowledge production in synergy with humans. A notable trend is the use of Multi-Agent Systems (MAS) to simulate the collaborative ideation processes of human research teams (Schmidgall & Moor, 2025a) and to empower AI with stronger reasoning capabilities, transforming it from a passive data processor into an active knowledge explorer. The ideal form of this stage is the "agent laboratory", an automated research environment capable of autonomously advancing most research phases while retaining critical interfaces for human oversight (Schmidgall et al., 2025b).

**Stage II: Corpus-centric stage.** In the second stage of the corpus-centric stage, AI’s functional role shifts to that of a "macro analyst", where its core task is no longer to create firsthand knowledge but to perform deep mining and systematic synthesis of the vast existing scholarly corpus. Frontier methods include constructing an "Algorithm Evolution

Graph" (AEG) to trace the intellectual lineage of a field (Wu & Yu, 2024; Wu et al., 2025) and modeling the scientific discovery process itself, such as exploring "scaling laws" (Zhang et al., 2025) and "swarm intelligence" (Jimenez-Romero et al., 2025), to reveal macro-level knowledge structures and evolutionary patterns.

**Stage III: Post-paper stage.** In the final stage of the post-paper stage, AI functions as an "impact amplifier", aiming to bridge the gap between knowledge creation and its ultimate impact. Its core mission is to maximize the value of research findings through two complementary strategies. The first is to enhance point-to-point communication efficiency by automating the generation of consistent, multimodal materials, as explored by systems like Paper2Presentation (Xiong et al., Forthcoming). The second, and more transformative, strategy is to enable large-scale knowledge sharing and democratization through the construction of open, interactive knowledge platforms and databases, as exemplified by AlphaFold. The theoretical contribution of this stage lies in extending the "research objects" (ROs) model, originally for reproducibility (Bechhofer et al., 2010), to a new paradigm aimed at enhancing research communicability.

These three stages define the operational 'where' and 'when' of AI's integration. The following parts turn to exploring the interaction models of human-AI collaboration, as these models are not static across the research lifecycle.

## The Evolution of Human-AI Collaboration Models

In the AI-driven research ecosystem, human-AI collaboration is not a monolithic model but rather follows a clear evolutionary path along the axes of AI autonomy and the depth of synergy. This part deconstructs three typical human-AI collaboration models—tool, assistant, and participant (Xiong et al. 2024a)—to reveal the internal mechanisms of this evolution and to lay the groundwork for a systematic discussion in following part on how they empower researcher thinking.

**Model I: AI as a research tool (ART).** In its foundational role, AI functions as a passive, human-directed capability enhancer, designed to improve the efficiency and accuracy of specific tasks rather than making autonomous judgments. Consequently, the human-AI interaction is characterized by a unidirectional "command-execution" model, where the human is the sole decision-making agent and AI faithfully executes tasks. Engaging in this model substantially strengthens the researcher's computational thinking by automating workflows and data processing. However, over-reliance also introduces the potential risk of dulling critical thinking, a point that will be explored in subsequent sections.

**Model II: AI as a research assistant (ARA).** The evolution to the second model marks AI's transition into a proactive cognitive partner with contextual understanding, capable of providing suggestions and optimizing processes. This shift transforms the collaboration model into a bidirectional "dialogue-refinement" loop, where the researcher and AI engage in an iterative cycle of proposal and optimization. In turn, this interactive model places new demands on the researcher's critical and creative thinking, requiring them not only to evaluate the soundness of the AI's suggestions but also to become adept at using them to spark insights that transcend their own cognitive boundaries.

**Model III: AI as research participants (ARPs).** The most advanced model elevates AI to the status of an autonomous co-creative agent, capable of independently advancing parts of the research process as either a "research agent" or a "research subject". This deep integration fosters a "co-creation-validation" model, where AI might autonomously generate novel hypotheses, positioning the human as a higher-level validator, interpreter, and ethical supervisor. This ultimate form of collaboration comprehensively challenges and reshapes the researcher's cognitive skills, demanding advanced computational thinking to manage autonomous systems, deep critical scrutiny of AI-generated knowledge, and a capacity for collaborative creativity in partnership with AI. Table 1 summarizes the key characteristics, autonomy levels, and human roles of the three collaboration models, alongside their respective impacts on research thinking.

| Model | Characteristic | level of AI autonomy | Human role | Impact on research thinking |
| --- | --- | --- | --- | --- |
| Model I: ART ($c_1$) | Passive ability enhancer | Low | Process control | Strengthens computational thinking |
| Model II: ARA ($c_2$) | Proactive Cognitive Partner | Medium | Strategic guidance | Sparks creative & critical thinking |
| Model III: ARPs ($c_3$) | Autonomous co-creative agent | High | Result validate and interpret | Reshapes critical, creative, computational thinking |

Table 1: A Comparation of human-AI collaboration models. ART means AI as a research tool, ARA means AI as a research assistant, ARPs menas AI as research participants.

Building upon the preceding discussions of both AI-empowered research stages and human-AI collaboration models, we can further observe that these two dimensions do not exist in isolation. While "functional positioning" ($F$) defines the temporal and task-oriented context of AI’s involvement, the "collaboration model" ($C$) prescribes the cognitive essence of the interaction. These two dimensions are not linearly dependent but rather constitute an orthogonal analytical space. Formally, any specific state of AI-empowered research, denoted as $S$, can be represented as an ordered pair within the Cartesian product of the two sets:

$$S \in C \times F = \{(c, f) \mid c \in C, f \in F\} \tag{1}$$

Where the set of collaboration models is $C = \{c_1, c_2, c_3\}$ (Tool, Assistant, Participant), and the set of functional positionings is $F = \{f_1, f_2, f_3\}$ (Intelligent Collaborator, Macro Analyst, Impact Amplifier). This orthogonality implies that a single functional stage (e.g., $f_1$) can be executed through different human-AI collaboration models ($c_i$), and vice versa. This structural deconstruction provides a rigorous basis for evaluating how different human-AI collaboration models reshape the researcher's cognitive processes. Building on this theoretical mapping, the following section will explore the specific impact of these models on research thinking.

## Al-Empowered Research Thinking Paradigms

As delineated in the previous part, the evolution from AI as a tool to AI as an assistant and finally AI as participant is not merely a technical progression. The most profound impact of these human-AI collaboration models lies in their capacity to reshape the core cognitive capacities of researchers. To systematically understand this impact, this paper proposes the "3C thinking" paradigm, which integrates critical, creative, and computational thinking to ensure that AI serves as an augmenter for the researcher's core ability (Xiong et al., 2024b). This 3C thinking" paradigm is directly correlated with the three human-AI collaboration models, as summarized in the Table 1.

**Paradigm I: AI-empowered critical thinking.** A core challenge for researchers is to maintain systematic, critical judgment amidst a deluge of literature, a task often hampered by individual cognitive limitations. AI's intervention provides an unprecedented "cognitive scaffold" and a "dialectical referent", shifting the researcher's critical thinking from passive knowledge absorption to proactive, critical inquiry. This empowerment mechanism is realized through the synergy of AI's multiple roles. As an assistant, AI can rapidly process information, presenting argumentative structures and potential contradictions to aid researchers in efficient critical assessment (Correia et al., 2024; Szmyd & Mitera, 2024). As a participant, autonomous debating systems (e.g., IBM Project Debater) provide an excellent referent for researchers to reflect on the fundamental differences between machine reasoning and human value-based judgment (Slonim et al., 2021). However, researchers must remain vigilant against the risks of "algorithmic dependence" and the "dulling of critical thinking" (Ferrucci et al., 2013). The new paradigm must therefore be one of "human-AI collaborative critical inquiry," guiding researchers to leverage AI for efficient logical scanning while retaining the ultimate responsibility for interpretation and upholding academic integrity (Bender et al., 2021; Bianchi, 2024).

**Paradigm II: AI-empowered creative thinking.** Researchers often face an "innovation bottleneck", finding it difficult to break free from existing knowledge frameworks. Generative AI offers a breakthrough, acting as an "ideation catalyst" that helps researchers leap from knowledge reproduction to innovative emergence. AI's multiple roles provide diverse pathways for sparking creativity. As an assistant, it can serve as an "inspiration engine" during brainstorming, offering novel perspectives through non-linear knowledge combinations (Gabriel et al., 2024; Gobet & Sala, 2019). As a participant, the originality of its own outputs becomes a prime case study for researchers to investigate the nature of creativity itself (Gabriel et al., 2024). To avoid the pitfall of "innovation convergence" (Elgammal et al., 2017), the new creative process should be one of human-AI symbiotic co-evolution. Researchers must strategically use AI to expand ideation but, more importantly, must filter, deepen, and reframe AI-proffered possibilities based on their unique human insight, ensuring that the final academic innovation is driven by human intellect.

**Paradigm III: AI-empowered computational thinking.** Computational thinking requires the ability to formalize and structure complex problems in an algorithmic manner (Wing, 2006), a significant barrier for many researchers outside of computer science. AI here acts as an "intelligent scaffold", lowering the technical barrier and enabling researchers to engage with the core logic of computational thinking earlier. AI’s multiple roles provide a ladder for this advancement. At a foundational level, as an assistant, it automates complex computational tasks, allowing researchers to focus on higher-order problem modeling (Arulkumaran et al., 2017). At an advanced level, as a participant that autonomously learns novel strategies (e.g., AlphaGo Zero), it provides a "computational strategy model" for researchers to analyze and learn from (Silver et al., 2017). To foster "critical validation" over "blind trust", the new paradigm must emphasize "collaborative verification". Researchers must be trained to actively supervise and validate every step of the AI's computational process and to be accountable for its ethical implications (Grover & Pea, 2013), thereby cultivating the leadership needed to architect and govern complex human-AI intelligent systems.

# Theoretical Validation through the Case of AlphaFold Lifecycle

To theoretically validate the real-world explanatory power of the three-stage framework proposed in this paper, we introduce a landmark case: DeepMind's AlphaFold (Jumper et al., 2021). Its complete lifecycle, from inception to evolution, provides a near-perfect real-world validation for the process part of the proposed theoretical framework.

Stage I (Pre-paper): Knowledge creation as an "intelligent collaborator". The pre-paper stage of our framework, centered on 0-to-1 original knowledge creation, is powerfully epitomized by the genesis of AlphaFold. Confronting the 50-year-old grand challenge of protein structure prediction, AlphaFold utilized deep learning to predict the 3D structure of proteins with atomic-level accuracy (Jumper et al., 2021). This breakthrough and its profound impact have prompted discussions regarding its standing for a Nobel Prize (Abriata, 2024). From its initial breakthrough to the development of AlphaFold 3 for predicting biomolecular interactions (Abramson et al., 2024), AI in this process perfectly embodied the role of an "intelligent collaborator", working in synergy with human scientists to push the frontiers of knowledge in the life sciences.

Stage II (Corpus-centric): Knowledge synthesis as a "macro analyst". Following its groundbreaking discovery, the AlphaFold project seamlessly transitioned into what our framework defines as the corpus-centric stage. It achieved this by transforming its own predictive outputs into a new, publicly accessible "knowledge corpus" covering over 214 million protein sequences (Varadi et al., 2024). At this point, AI's role correspondingly evolved into that of a "macro analyst". Researchers globally could now leverage AI to perform macro-level systematic analyses on this vast structural database, such as creating evolutionary maps or discovering new protein families. With the advent of new tools like AlphaFold 3, this analytical capability has expanded to predicting complex molecular interactions, enabling a systems-level understanding of life processes (Abramson et al., 2024). This clearly exemplifies the core principle of this stage: leveraging an AI-generated corpus to synthesize and distill insights for a higher-level understanding.

Stage III (Post-paper): Knowledge dissemination as an "impact amplifier”. Finally, AlphaFold's lifecycle offers a compelling illustration of the post-paper stage, where AI functions as an "impact amplifier". AlphaFold achieved this not through conventional communication materials, but via a more disruptive strategy of knowledge democratization. Its core initiative—making all predicted structures freely available through a public database—has acted as an "AI-qualizer", significantly democratizing scientific knowledge (Divakaruni et al., 2025). The immense impact of this strategy has been widely validated over the past two years (Kovalevskiy et al., 2024), not only accelerating research in applied fields like drug discovery (Guo et al., 2024) but also serving as a bridge between functional, systems, and structural biology, thereby driving a paradigm shift in the life sciences (Szczepski & Jaremko, 2025). In summary, the complete journey of AlphaFold, from its inception and evolution to its global impact, clearly maps onto and validates our proposed three-stage process model of knowledge creation, analysis, and dissemination.

# Empirical Verification through the Case of Paper2Presentation System

The preceding sections of this paper have systematically constructed a theoretical framework for AI-empowered research (Xiong et al., 2025b), yet the validity of any theory must be tested through practice. To bridge the gap between theory and practice, this section utilizes a concrete case study to empirically verify the framework's core process divisions, specifically testing the three-stage research process within stage III (knowledge dissemination) and demonstrating how the three human-AI collaboration models $(c_1, c_2, c_3)$ are involved during this lifecycle stage. In the AI-driven research ecosystem, despite significant progress in the knowledge creation stage (Ghafarollahi & Buehler, 2025; Gottweis et al., 2025), the "last mile" of research—knowledge dissemination—remains a critical bottleneck.

Therefore, this section presents Paper2Presentation as a case study designed to empirically test a central hypothesis: in AI-assisted research dissemination, prioritizing cross-modal narrative consistency yields superior overall communication effectiveness compared to the isolated optimization of single-modality outputs.

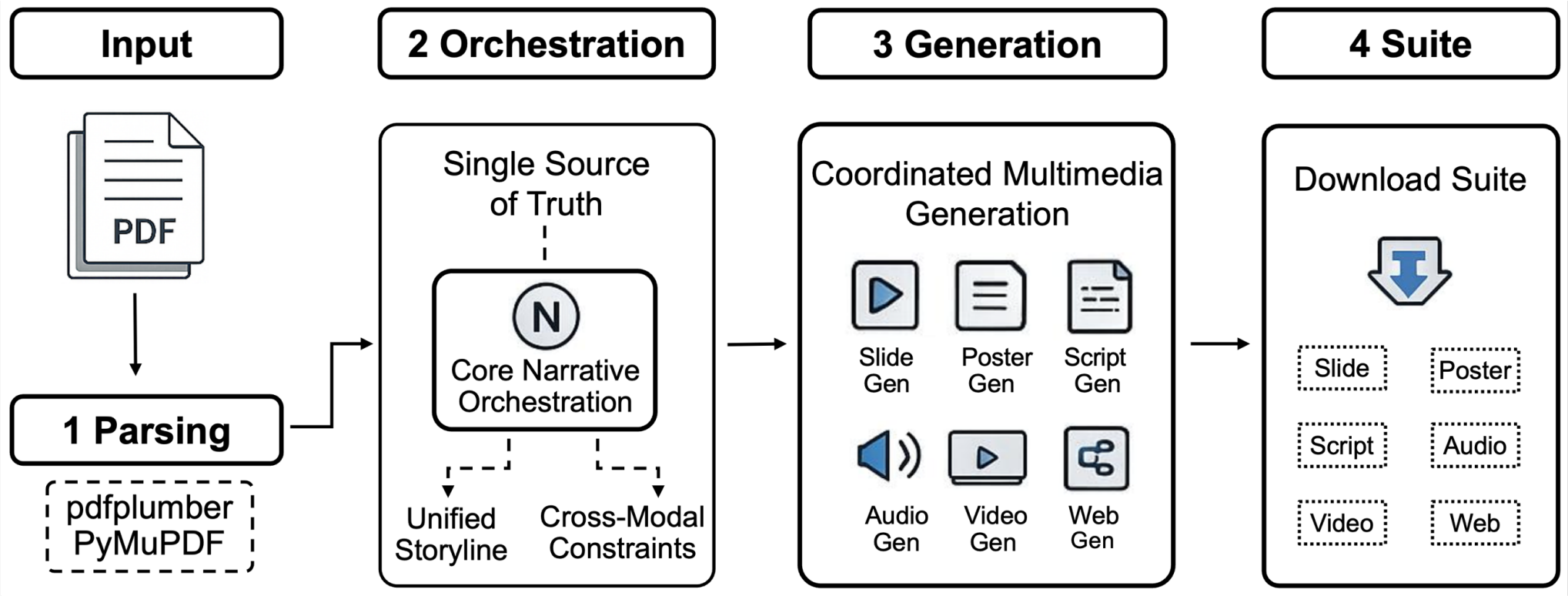

Figure 2: Overall system architecture of the Paper2Presentation system.

## The Paper2Presentation Case Study

To test the aforementioned hypothesis, the core design philosophy of our system is the establishment of a "core narrative orchestration module" that serves as a "single source of truth". This design is intended to counteract the "narrative fragmentation" that can result from using isolated, single-modality tools such as PPTAgent (Zheng et al., 2025) or Paper2Poster (Pang et al., 2025).

Crucially, our system's architecture (Figure 2) is a direct implementation of the three human-AI collaboration models ($C$) proposed in our framework. The parsing module, leveraging tools like pdfplumber, acts as a passive tool ($c_1$), executing specific extraction tasks as directed. The orchestration module, which serves as the "brain" to create a unified storyline, embodies the proactive assistant ($c_2$), transforming unstructured input into a structured "core narrative structure $N$". Finally, the generation agents (e.g., Slide Gen, Poster Gen) operate as autonomous participants ($c_3$), co-creating the final suite.

This multiple human-AI collaboration models allows to empirically test the proposed theoretical framework. The system's downstream agents use $N$ as their sole, authoritative source of instruction to generate a complete, multimodal presentation suite $S$ in a parallel and coordinated fashion. This fundamentally ensures that all output materials maintain a high degree of consistency in their core arguments and key information.

## Experimental Validation and Key Findings

Our experiments were designed to provide quantitative evidence for the framework’s core hypotheses through a comprehensive evaluation protocol. By comparing Paper2Presentation against end-to-end models like GPT-4o and specialized single-modality systems such as PPTAgent (Zheng et al., 2025) and Paper2Poster (Pang et al., 2025), we assessed its performance across both automated metrics and holistic qualitative judgements

The results provide strong empirical support for our theoretical assumptions. While specialized models occasionally show marginal advantages in isolated technical metrics (such as local text-overlap), they exhibit a notable deficiency in overall communicative effectiveness. This performance gap reveals a critical insight: the isolated optimization of a single task does not guarantee the success of the final research output. Instead, the superior holistic performance of our system validates the "holistic consistency first" strategy, which is only achievable through the synergy of different human-AI collaboration models.

| Model | ROUGE-L↑ | CLIP-S↑ | VLM Score (1-5)↑ |
| --- | --- | --- | --- |
| GPT-4o | 0.41 | 0.76 | 3.1 |
| PPTAgent | 0.48 | 0.50 | 2.1 |
| Paper2Poster | 0.45 | 0.75 | 3.5 |
| Paper2Presentation | 0.47 | 0.76 | 4.5 |

Table 2 Main experimental results for Paper2Presentation.

Beyond its technical success, Paper2Presentation serves as a successful case study that offers insights extending beyond the system itself. Its primary significance lies in providing an empirical test of the theoretical framework's core process divisions. By operationalizing the Stage III (Knowledge Dissemination), the system demonstrates how the three human-AI collaboration models can be integrated to bridge the "last mile" of the research lifecycle. This case confirms that the orthogonal analytical space (the intersection of functional positionings and collaboration models) provides an effective roadmap for building the next generation of research platforms.

# Implementation Protocols for the Theoretical Framework

To provide the practical implementability of the proposed theoretical framework, this section establishes specific implementation protocols and evaluative metrics for its two most critical components: human-AI collaboration models and research thinking paradigms.

## Implementing Human-AI Collaboration Models

To formalize the distinctions between different human-AI collaboration models and provide operational guidance, we define these models based on interaction architecture and the locus of control rather than model capacity alone. While the underlying large language models (LLMs) may remain constant, the specific collaboration model is determined by the system’s engineering of state and workflow. Drawing on recent frameworks for agentic design patterns (Dao et al., 2025) and collection-centric workflows (Fok et al., 2024), we define the distinctions as follows:

- ART ($c_1$): stateless execution. The architecture is characterized by atomic, human-initiated function calls with no persistence of state between turns. The system functions as a rigid executor where the human explicitly defines the process.
- ARA ($c_2$): stateful context with RAG. The architecture incorporates long-term memory and retrieval-augmented generation (RAG). The interaction shifts to a bi-directional loop where the user defines the goal, and the system retains context to offer iterative refinements.

- ARPs ($c_3$): autonomous agentic loop. The architecture implements a recursive "Plan-Act-Observe" loop (Dao et al., 2025). The system maintains a dynamic "world model" of the research project, allowing it to autonomously decompose high-level objectives into executable sub-tasks and self-correct errors without human intervention.

It is worth noting that the model ARPs ($c_3$) is being realized in frontier "AI for Science" systems. Recent breakthroughs validate the feasibility of this autonomous architecture across the research lifecycle. For instance, "The AI Scientist" (Lu et al., 2024) demonstrates the capability of AI to conduct end-to-end knowledge creation—from ideation to manuscript generation—validating our framework's premise that AI can transcend the role of a drafter to become a primary author of scientific discovery. Similarly, "Coscientist" (Boiko et al., 2023; MacKnight et al., 2025) demonstrates that Participant-level agents can extend into the physical world, autonomously planning chemical syntheses and controlling laboratory hardware.

A critical implication for system architects is the design principle of "Adaptive Autonomy." Future AI research platforms should utilize a "Dual-Interface" architecture, allowing researchers to dynamically toggle between tool mode (for precise micro-control) and participant mode (for autonomous macro-delegation):

- Tool Mode (Micro-control): For tasks requiring precise human intervention and oversight.
- Participant Mode (Macro-delegation): For offloading complex, end-to-end workflows to autonomous agents.

This flexible orchestration capability is currently being pioneered by underlying infrastructures such as AutoGen Studio (Dibia et al., 2024), which enables the construction of multi-agent graphs, and SciAgents (Ghafarollahi & Buehler, 2025), which utilizes graph-based reasoning to uncover hidden relationships in scientific data. Furthermore, tool-augmented approaches like SciAgent (Ma et al., 2024) illustrate how such architectures can dynamically bind external tools to solve complex reasoning tasks, effectively bridging the gap between ARA ($c_2$) and ARPs ($c_3$).

## Evaluative Metrics for Research Thinking Paradigms

In addition to the implementation of collaboration models, the methods to evaluate the impact of AI on human research thinking is also necessary. To transition from theoretical abstraction to empirical validation, we propose the approach for operationalizing the 3C framework using computational social science methods. We map the abstract cognitive shifts defined in our theory (Xiong et al., 2024b) to observable behavioral markers, creating a quantifiable matrix for future user studies.

For critical thinking, measuring verification intensity is crucial in the AI-empowered era, where the primary risk is "algorithmic dependence"—the passive acceptance of AI-generated hallucinations or biased outputs; we therefore redefine critical thinking operationally as Verification Intensity.

- Metric: *Rejection/Modification Rate* ($R_{mod}$). This metric quantifies the extent to which a researcher edits or rejects AI suggestions. A rate approaching zero indicates a "loss of vigilance."
- Evidence: This aligns with findings by Büçinca et al. (2021), who demonstrate that “cognitive forcing functions" are necessary to reduce overreliance in AI-assisted decision-making. Furthermore, Weidinger et al. (2021) emphasize that rigorous human-in-the-loop verification is the only safeguard against the socio-technical harms of large language models. Thus, a high $R_{mod}$ serves as a positive proxy for active critical engagement.

To assess creative thinking, we focus on measuring semantic expansion, given that while collaborative AI should function as an "ideation catalyst," there is a documented risk of "innovation convergence," where AI boosts individual quality but reduces collective diversity (Dell’Acqua et al., 2023). We operationally define creative thinking as Semantic Expansion.

- Metric: *Vector Distance* ($D_{vec}$). Utilizing embedding models (e.g., SBERT), researchers can calculate the semantic distance between the initial prompt ($V_{initial}$) and the final output ($V_{final}$).
- Evidence: Dell'Acqua et al. (2023) highlight the jagged technological frontier, showing that while AI aids productivity, it can homogenize outputs. A larger $D_{vec}$ indicates that the human-AI dyad successfully broke free from the user's initial cognitive fixation. This approach draws on design thinking assessment methodologies pioneered at Stanford (Auernhammer & Roth, 2021), adapting divergent thinking measurements to the vector space of LLM interactions.

Finally, regarding computational thinking, measuring abstraction capability becomes paramount as research shifts from manual execution to agent orchestration, representing the ability to decompose complex problems into algorithmic workflows.

- Metric: *Prompt Complexity* ($C_{prompt}$). This can be measured by analyzing the depth and modularity of the user's prompt chains.
- Evidence: Recent work by Fu et al. (2022) on complexity-based prompting demonstrates that multi-step reasoning capabilities are triggered by highly structured inputs. Similarly, Lee et al. (2024) validate that the quality of Chain-of-Thought (CoT) reasoning is a reliable indicator of higher-order logic. Therefore, an increase in $C_{prompt}$ over time signifies the enhancement of a researcher’s computational thinking skills.

In conclusion, this section transforms the unified theoretical framework into a set of actionable guidelines. We invite computer scientists to architect platforms supporting "Adaptive Autonomy" and cognitive scientists to utilize this matrix for empirical assessment, collectively advancing the field of AI for Science.

# Ethical Governance Across the Research Lifecycle

The integration of AI into the scientific lifecycle necessitates a co-evolving ethical governance program. As AI’s role and capabilities deepen across the three research stages, the nature of ethical challenges becomes increasingly complex. The field of AI-empowered research requires a nuanced, stage-specific analysis of these challenges and the implementation of robust mitigation strategies.

## Stage I: Authorship and Algorithmic Fairness

Within the pre-paper stage (Stage I), the core ethical tension arises from the conflict between AI's capacity for autonomous knowledge generation and the established academic principles of intellectual credit. This tension manifests in two primary risks: first, the attribution of intellectual contribution and the definition of authorship, as traditional norms are disrupted when an AI autonomously generates critical hypotheses, sparking debate over non-human authorship (Lund & Naheem, 2024; Moffatt & Hall, 2025); second, the introduction of algorithmic bias, which, when embedded at the outset, can propagate throughout the research pipeline and fundamentally compromise the fairness and validity of subsequent findings (Hanna et al., 2025). Effective governance requires proactive mechanisms, such as mandating "AI contribution statements" for transparency and adopting roadmaps for building "AI-ready data" to promote fairness at the source (Kidwai-Khan et al., 2024).

## Stage II: Systemic Bias and Interpretability

In the corpus-centric stage (Stage II), the central ethical conflict stems from the tension between AI's immense power to synthesize knowledge at scale and the risk of producing opaque, biased meta-analyses. Two primary risks emerge: first, the entrenchment and amplification of systemic biases, as a "macro analyst's" insights are highly dependent on its training data, meaning any existing biases within the scholarly corpus may be inherited and magnified (Li et al., 2025); second, the "black-box" nature of complex analytical models poses a significant threat to the interpretability and trustworthiness of the findings (Hassija et al., 2024). Mitigating these risks hinges on enhancing algorithmic transparency and fairness, with measures including the promotion of explainable AI to deconstruct the "black box" (Hassija et al., 2024) and the conscious curation of more diverse analytical corpora to counter systemic biases (Li et al., 2025).

## Stage III: Academic Integrity and Communication

In the post-paper stage (Stage III), the core ethical imperative is to balance impact amplification with the preservation of scientific integrity and responsible public communication. The capabilities of an AI "impact amplifier" introduce two core risks: first, information distortion, where AI's powerful generative capabilities may lead to misleading oversimplifications when popularizing complex research for broader audiences (Bago & Bonnefon, 2024); second, threats to academic integrity, as AI's deep involvement in the writing process creates complex ethical dilemmas regarding the demarcation of its contribution versus human authorship (Porsdam Mann et al., 2023). A twofold governance strategy is essential: to prevent distortion, a human-in-the-loop review mechanism led by domain experts is non-negotiable (Bago & Bonnefon, 2024); and to uphold integrity, the academic community must establish clear guidelines and declaration mechanisms for AI use, obligating authors to transparently disclose AI's specific role in their work (Porsdam Mann et al., 2023).

# Conclusion

To address the fragmented landscape of AI for Science, this paper proposes a unified multi-level theoretical framework that elucidates the evolution of human-AI collaboration and its impact on researcher cognition. We substantiated the framework's validity through a theoretical mapping of the AlphaFold lifecycle and an empirical evaluation of the Paper2Presentation system. Crucially, we translated these theoretical constructs into actionable operational guidelines, providing specific implementation principles for human-AI collaboration models and a quantitative assessment matrix to measure research thinking. This work offers a comprehensive roadmap for the community to move from isolated tools toward fully integrated, lifecycle-aware research platforms, embedding the ethos of responsible AI directly into the scientific discovery.

# Acknowledgments

This work is partially supported by the General Program of the National Natural Science Foundation of China (Grant No: 62277022).

# References

Abramson, J.; Adler, J.; Dunger, J.; Evans, R.; Green, T.; Pritzel, A.; ... and Jumper, J. M. 2024. Accurate Structure Prediction of Biomolecular Interactions with AlphaFold 3. *Nature* 630(8016): 493–500.

Abriata, L. A. 2024. The Nobel Prize in Chemistry: Past, Present, and Future of AI in Biology. *Communications Biology* 7(1): 1409.

Arulkumaran, K.; Deisenroth, M. P.; Brundage, M.; and Bharath, A. A. 2017. A Brief Survey of Deep Reinforcement Learning. *arXiv preprint arXiv:1708.05866*.

Auernhammer, J., and Roth, B. 2021. The Origin and Evolution of Stanford University’s Design Thinking: From Product Design to Design Thinking in Innovation Management. *Journal of Product Innovation Management* 38(6): 623–644.

Bago, B., and Bonnefon, J. F. 2024. Generative AI as a Tool for Truth. *Science* 385(6714): 1164–1165.

Bechhofer, S.; De Roure, D.; Gamble, M.; Goble, C.; and Buchan, I. 2010. Research Objects: Towards Exchange and Reuse of Digital Knowledge. *Nature Precedings* 1–1.

Bender, E. M.; Gebru, T.; McMillan-Major, A.; and Shmitchell, S. 2021. On the Dangers of Stochastic Parrots: Can Language Models Be Too Big? In *Proceedings of the 2021 ACM Conference on Fairness, Accountability, and Transparency*, 610–623.

Bianchi, I. 2024. Enhancing Critical Thinking in Education: Leveraging AI Tools and Technologies in Pedagogical Practice.

Boiko, D. A.; MacKnight, R.; Kline, B.; and Gomes, G. 2023. Autonomous Chemical Research with Large Language Models. *Nature* 624(7992): 570–578.

Büçinca, Z.; Malaya, M. B.; and Gajos, K. Z. 2021. To Trust or to Think: Cognitive Forcing Functions Can Reduce Overreliance on AI in AI-Assisted Decision-Making. *Proceedings of the ACM on Human-Computer Interaction* 5(CSCW1): 1–21.

Correia, A.; Água, P.; and Lobo, V. 2024. Adaptive Learning Design: Integrating AI to Personalize Critical Thinking Education. *EDULEARN24 Proceedings*, 7733–7741.

Dao, D.; Le, Q. M.; Lam, H. T.; Le, D. T.; Pham, Q. V.; O'Sullivan, B.; and Nguyen, H. D. 2025. Agentic Design Patterns: A System-Theoretic Framework. In *NeurIPS 2025 Workshop on Bridging Language, Agent, and World Models for Reasoning and Planning*.

Dell'Acqua, F.; McFowland III, E.; Mollick, E. R.; Lifshitz-Assaf, H.; Kellogg, K.; Rajendran, S.; ... and Lakhani, K. R. 2023. Navigating the Jagged Technological Frontier: Field Experimental Evidence of the Effects of AI on Knowledge Worker Productivity and Quality. *Harvard Business School Technology & Operations Mgt. Unit Working Paper* (24-013).

Dibia, V.; Chen, J.; Bansal, G.; Syed, S.; Fourney, A.; Zhu, E.; ... and Amershi, S. 2024. AutoGen Studio: A No-Code Developer Tool for Building and Debugging Multi-Agent Systems. *arXiv preprint arXiv:2408.15247*.

Divakaruni, A.; Bares, F.; and Phalippou, L. 2025. AI-qualizing Science. *bioRxiv*, 2025-02.

Elgammal, A.; Liu, B.; Elhoseiny, M.; and Mazzone, M. 2017. CAN: Creative Adversarial Networks, Generating ‘Art’ by Learning About Styles and Deviating from Style Norms. In *Proceedings of the 8th International Conference on Computational Creativity*, 96–103.

Ferrucci, D.; Levas, A.; Bagchi, S.; Gondek, D.; and Mueller, E. T. 2013. Watson: Beyond Jeopardy! *Artificial Intelligence* 199: 93–105.

Fok, R.; Lipka, N.; Sun, T.; and Siu, A. F. 2024. Marco: Supporting Business Document Workflows via Collection-Centric Information Foraging with Large Language Models. In *Proceedings of the 2024 CHI Conference on Human Factors in Computing Systems*, 1–20.

Fu, Y.; Peng, H.; Sabharwal, A.; Clark, P.; and Khot, T. 2022. Complexity-Based Prompting for Multi-Step Reasoning. *arXiv preprint arXiv:2210.00720*.

Gabriel, I.; Manzini, A.; Keeling, G.; Hendricks, L. A.; Rieser, V.; Iqbal, H.; ... and Manyika, J. 2024. The Ethics of Advanced AI Assistants. *arXiv preprint arXiv:2404.16244*.

Ghafarollahi, A., and Buehler, M. J. 2025. SciAgents: Automating Scientific Discovery through Bioinspired Multi-Agent Intelligent Graph Reasoning. *Advanced Materials* 37(22): 2413523.

Gobet, F., and Sala, G. 2019. How Artificial Intelligence Can Help Us Understand Human Creativity. *Frontiers in Psychology* 10: 1401.

Gottweis, J.; et al. 2025. Towards an AI Co-Scientist. *arXiv preprint arXiv:2502.18864*.

Grover, S., and Pea, R. 2013. Computational Thinking in K-12: A Review of the State of the Field. *Educational Researcher* 42(1): 38–43.

Guo, S. B.; Meng, Y.; Lin, L.; Zhou, Z. Z.; Li, H. L.; Tian, X. P.; and Huang, W. J. 2024. Artificial Intelligence AlphaFold Model for Molecular Biology and Drug Discovery: A Machine-Learning-Driven Informatics Investigation. *Molecular Cancer* 23(1): 223.

Hanna, M. G.; et al. 2025. Ethical and Bias Considerations in Artificial Intelligence/Machine Learning. *Modern Pathology* 38(3): 100686.

Hassija, V.; Chamola, V.; Mahapatra, A.; Singal, A.; Goel, D.; Huang, K.; ... and Hussain, A. 2024. Interpreting Black-Box Models: A Review on Explainable Artificial Intelligence. *Cognitive Computation* 16(1): 45–74.

Jimenez-Romero, C.; Yegenoglu, A.; and Blum, C. 2025. Multi-Agent Systems Powered by Large Language Models: Applications in Swarm Intelligence. *Frontiers in Artificial Intelligence* 8: 1593017.

Jumper, J.; Evans, R.; Pritzel, A.; Green, T.; Figurnov, M.; Ronneberger, O.; ... and Hassabis, D. 2021. Highly Accurate Protein Structure Prediction with AlphaFold. *Nature* 596(7873): 583–589.

Kidwai-Khan, F.; Wang, R.; Skanderson, M.; Brandt, C. A.; Fodeh, S.; and Womack, J. A. 2024. A Roadmap to Artificial Intelligence (AI): Methods for Designing and Building AI Ready Data to Promote Fairness. *Journal of Biomedical Informatics* 154: 104654.

Kovalevskiy, O.; Mateos-Garcia, J.; and Tunyasuvunakool, K. 2024. AlphaFold Two Years On: Validation and Impact. *Proceedings of the National Academy of Sciences* 121(34): e2315002121.

Lee, G. G.; Latif, E.; Wu, X.; Liu, N.; and Zhai, X. 2024. Applying Large Language Models and Chain-of-Thought for Automatic Scoring. *Computers and Education: Artificial Intelligence* 6: 100213.

Li, L.; Mathrani, A.; and Susnjak, T. 2025. Transforming Evidence Synthesis: A Systematic Review of the Evolution of Automated Meta-Analysis in the Age of AI. *arXiv preprint arXiv:2504.20113*.

Lu, C.; Lu, C.; Lange, R. T.; Foerster, J.; Clune, J.; and Ha, D. 2024. The AI Scientist: Towards Fully Automated Open-Ended Scientific Discovery. *arXiv preprint arXiv:2408.06292*.

Lund, B. D., and Naheem, K. T. 2024. Can ChatGPT Be an Author? A Study of Artificial Intelligence Authorship Policies in Top Academic Journals. *Learned Publishing* 37(1): 13–21.

Ma, Y.; Gou, Z.; Hao, J.; Xu, R.; Wang, S.; Pan, L.; ... and Chen, W. 2024. SciAgent: Tool-Augmented Language Models for Scientific Reasoning. *arXiv preprint arXiv:2402.11451*.

MacKnight, R.; Boiko, D. A.; Regio, J. E.; Gallegos, L. C.; Neukomm, T. A.; and Gomes, G. 2025. Rethinking Chemical Research in the Age of Large Language Models. *Nature Computational Science* 1–12.

Moffatt, B., and Hall, A. 2025. Is AI My Co-Author? The Ethics of Using Artificial Intelligence in Scientific Publishing. *Accountability in Research* 32(8): 1313–1329.

Pang, W.; Lin, K. Q.; Jian, X.; He, X.; and Torr, P. 2025. Paper2Poster: Towards Multimodal Poster Automation from Scientific Papers. *arXiv preprint arXiv:2505.21497*.

Porsdam Mann, S.; Earp, B. D.; Nyholm, S.; Danaher, J.; Møller, N.; Bowman-Smart, H.; ... and Savulescu, J. 2023. Generative AI Entails a Credit–Blame Asymmetry. *Nature Machine Intelligence* 5(5): 472–475.

Romera-Paredes, B.; Barekatain, M.; Novikov, A.; Balog, M.; Kumar, M. P.; Dupont, E.; ... and Fawzi, A. 2024. Mathematical Discoveries from Program Search with Large Language Models. *Nature* 625(7995): 468–475.

Schmidgall, S., and Moor, M. 2025a. Agentrxiv: Towards Collaborative Autonomous Research. *arXiv preprint arXiv:2503.18102*.

Schmidgall, S.; Su, Y.; Wang, Z.; Sun, X.; Wu, J.; Yu, X.; ... and Barsoum, E. 2025b. Agent Laboratory: Using LLM Agents as Research Assistants. *arXiv preprint arXiv:2501.04227*.

Silver, D.; Schrittwieser, J.; Simonyan, K.; Antonoglou, I.; Huang, A.; Guez, A.; ... and Hassabis, D. 2017. Mastering the Game of Go without Human Knowledge. *Nature* 550(7676): 354–359.

Slonim, N.; Bilu, Y.; Alzate, C.; Bar-Haim, R.; Bogin, B.; Bonin, F.; ... and Aharonov, R. 2021. An Autonomous Debating System. *Nature* 591(7850): 379–384.

Szczepski, K., and Jaremko, Ł. 2025. AlphaFold and What Is Next: Bridging Functional, Systems and Structural Biology. *Expert Review of Proteomics* 22(2): 45–58.

Szmyd, K., and Mitera, E. 2024. The Impact of Artificial Intelligence on the Development of Critical Thinking Skills in Students. *European Research Studies Journal* 27(2): 1022–1039.

Varadi, M.; Bertoni, D.; Magana, P.; Paramval, U.; Pidruchna, I.; Radhakrishnan, M.; ... and Velankar, S. 2024. AlphaFold Protein Structure Database in 2024: Providing Structure Coverage for over 214 Million Protein Sequences. *Nucleic Acids Research* 52(D1): D368–D375.

Weidinger, L.; Mellor, J.; Rauh, M.; Griffin, C.; Uesato, J.; Huang, P. S.; ... and Gabriel, I. 2021. Ethical and Social Risks of Harm from Language Models. *arXiv preprint arXiv:2112.04359*.

Wing, J. M. 2006. Computational Thinking. *Communications of the ACM* 49(3): 33–35.

Wu, H., and Yu, X. 2024. The Importance of Modular Structure in Artificial Intelligence Algorithm Evaluation. In *2024 International Conference on Intelligent Education and Intelligent Research (IEIR)*, 1–6. IEEE.

Wu, H.; Wang, T.; and Yu, X. 2025. The Relationship Between Problem Features and Algorithm Evaluation Methods in Artificial Intelligence. *Journal of Educational Technology and Innovation* 7(1).

Xiong, F.; Yu, X.; and Leong, H. W. 2024a. AI-Empowered Human Research Integrating Brain Science and Social Sciences Insights. In *2024 International Conference on Intelligent Education and Intelligent Research (IEIR)*, 1–8. IEEE.

Xiong, F.; Yu, X.; and Leong, H. W. 2024b. Critical Review of AI-Driven Human Research Intelligence: Integrating 3C Theory of Cognition, Emotion, and Thinking in Human-AI Interaction. In *2024 International Conference on Intelligent Education and Intelligent Research (IEIR)*, 1–6. IEEE.

Xiong, F.; Yu, X.; Leong, H. W.; and Ma, A. 2025a. AI-Driven Research Ecosystem: Unifying Human-AI Collaboration Models and New Research Thinking Paradigms. *Journal of Educational Technology and Innovation* 7(1).

Xiong, F.; Yu, X.; and Wu, H. 2025b. A Three-Stage Framework for Navigating AI-Empowered Scientific Research. In *2025 International Conference on Intelligent Education and Intelligent Research (IEIR)*. IEEE.

Xiong, F.; Yu, X.; and Ming, H. Forthcoming. Paper2Presentation: PPT-Centric Presentation Material Generation Based on Interactive Content Organization and Multi-Agents. *Symmetry*.

Zhang, P.; et al. 2025. Scaling Laws in Scientific Discovery with AI and Robot Scientists. *arXiv preprint arXiv:2503.22444*.

Zheng, H.; et al. 2025. PPTAgent: Generating and Evaluating Presentations Beyond Text-to-Slides. In *Proceedings of the 2025 Conference on Empirical Methods in Natural Language Processing*, 14413–14429.